\documentclass{article}
\usepackage{iclr2027_conference,times}

\usepackage{amsmath,amsfonts,bm}

\def\eqref#1{equation~\ref{#1}}

\def\1{\bm{1}}

\DeclareMathAlphabet{\mathsfit}{\encodingdefault}{\sfdefault}{m}{sl}
\SetMathAlphabet{\mathsfit}{bold}{\encodingdefault}{\sfdefault}{bx}{n}

\usepackage{graphicx}
\usepackage{booktabs}
\usepackage{amsthm}
\usepackage{amsmath}
\usepackage{hyperref}
\hypersetup{
  hidelinks,
  pdftitle={KU-GAD: Rethinking Semi-Supervised Graph Anomaly Detection with Known-Unlabeled Discrimination},
  pdfauthor={Ziyao Lin, Gaichao Li, Jinsong Chen, Kun He},
  pdfsubject={Accepted at ICLR 2027}
}
\usepackage{url}
\usepackage{placeins}

\title{KU-GAD: Rethinking Semi-Supervised Graph Anomaly Detection with\\
Known--Unlabeled Discrimination}
\author{Ziyao Lin\textsuperscript{1} \quad Gaichao Li\textsuperscript{1}
\quad Jinsong Chen\textsuperscript{2,*} \quad Kun He\textsuperscript{1,*}\\
\normalfont\textsuperscript{1}Huazhong University of Science and Technology\\
\normalfont\textsuperscript{2}Central China Normal University\\
\normalfont\textsuperscript{*}Corresponding authors: \\
\texttt{guangnianchenai@ccnu.edu.cn}, \texttt{brooklet60@hust.edu.cn}}
\newcommand{\name}{KU-GAD}

\newcommand{\tablefont}{\footnotesize}
\newtheorem{populationproposition}{Proposition}

\iclrfinalcopy

\begin{document}

\maketitle
\lhead{Accepted at ICLR 2027}

\begin{abstract}

Semi-supervised graph anomaly detection (GAD) typically has access to only a small set of verified normal nodes, while anomaly labels remain unavailable. Existing methods infer anomaly information indirectly through normality modeling or surrogate signals, leaving unclear whether the observed unlabeled population can provide direct supervision for anomaly ranking. In this work, we revisit this setting from a population perspective and show that, under a fixed representation and representative normal sampling, the optimal known-unlabeled discrimination score preserves the anomaly-to-normal likelihood-ratio ordering.
Based on this insight, we propose KU-GAD, a theory-guided framework for estimating anomaly ranking scores from multi-scale graph representations. Since anomalies may arise from different structural contexts, KU-GAD constructs normal-calibrated multi-hop graph responses to capture anomaly evidence across propagation scales. A hop-sequence Transformer is then employed to adaptively aggregate these responses and produce anomaly scores optimized by the known-unlabeled objective. Extensive experiments on seven graph anomaly detection benchmarks demonstrate the effectiveness of KU-GAD, with further analyses validating the importance of graph context, calibration, and normal-reference quality.

\end{abstract}

\section{Introduction}
\label{sec:introduction}

Graph anomaly detection (GAD) aims to identify nodes whose attributes,
structures, or interactions deviate from normal patterns. In realistic
scenarios, however, anomaly labels are often unavailable, while only a limited
set of verified normal nodes can be obtained. Because node-level GAD typically
assigns continuous anomaly scores to prioritize suspicious nodes, the ordering
induced by these scores is central even when no fixed operating threshold is
specified. We study this limited-normal semi-supervised setting, where anomaly
scores must be learned without access to anomaly labels during training.

Existing semi-supervised GAD methods obtain anomaly-side information through
different indirect routes. Normality-based methods such as RHO learn patterns
from verified normals and score deviations from them~\citep{ai2025rho};
generation-based methods such as GGAD and TAQ-GAD construct pseudo anomalies for
discriminative training~\citep{qiao2024generative,guo2026taqgad}; and GraphNC
extracts signals from unlabeled nodes through teacher-mediated normality
calibration~\citep{zeng2026graphnc}. These approaches infer, synthesize, or
mediate the anomaly-side signal. This leaves a more basic question:
\emph{can the observed unlabeled population itself provide a direct training
signal for anomaly ranking?}

We revisit this setting from a population perspective. For a fixed
graph-induced representation $\mathbf z$, let $p_N(\mathbf z)$ and
$p_A(\mathbf z)$ denote the normal and anomalous densities, and let
$0<\pi_A<1$ denote the anomaly prevalence. Although the identity of each
anomalous node in the unlabeled set $U$ is unknown, the observed target
population satisfies
\[
p_U(\mathbf z)
=
(1-\pi_A)p_N(\mathbf z)+\pi_A p_A(\mathbf z),
\]
and therefore
\[
\frac{p_U(\mathbf z)}{p_N(\mathbf z)}
=
(1-\pi_A)
+
\pi_A\frac{p_A(\mathbf z)}{p_N(\mathbf z)}.
\]
Thus, individual anomaly identities may be unavailable while the unlabeled
population still carries anomaly-side information through its distributional
contrast with normality.

Viewing population discrimination through its density-ratio interpretation
~\citep{blanchard2010semi,hido2008inlier,hido2010statistical,menon2016linking},
we characterize the ranking induced by the known--unlabeled contrast in the
limited-normal GAD setting. When the known normals are representative of the
target normal population, the population-optimal balanced discriminator
satisfies
\[
s^*(\mathbf z)
=
\log\frac{p_U(\mathbf z)}{p_N(\mathbf z)}
=
\log\left[
(1-\pi_A)
+
\pi_A\frac{p_A(\mathbf z)}{p_N(\mathbf z)}
\right].
\]
For a fixed representation, this score is strictly monotonic in the
anomaly-to-normal likelihood ratio and therefore preserves its ordering,
without requiring the identities of anomalous nodes in $U$ or an estimate of
$\pi_A$. This gives direct known--unlabeled discrimination a population-level
anomaly-ranking interpretation.

This population result identifies a supervision signal, but it does not by
itself provide a graph representation on which that signal can be effectively
learned. In attributed graphs, node attributes alone may be insufficient when
anomalous behavior arises from neighborhood interactions or appears at
different structural scales. Realizing the population principle in such cases therefore
requires representations that expose both node-level and graph-contextual
deviations.

\begin{figure*}[t]
\centering
\includegraphics[width=0.98\textwidth]{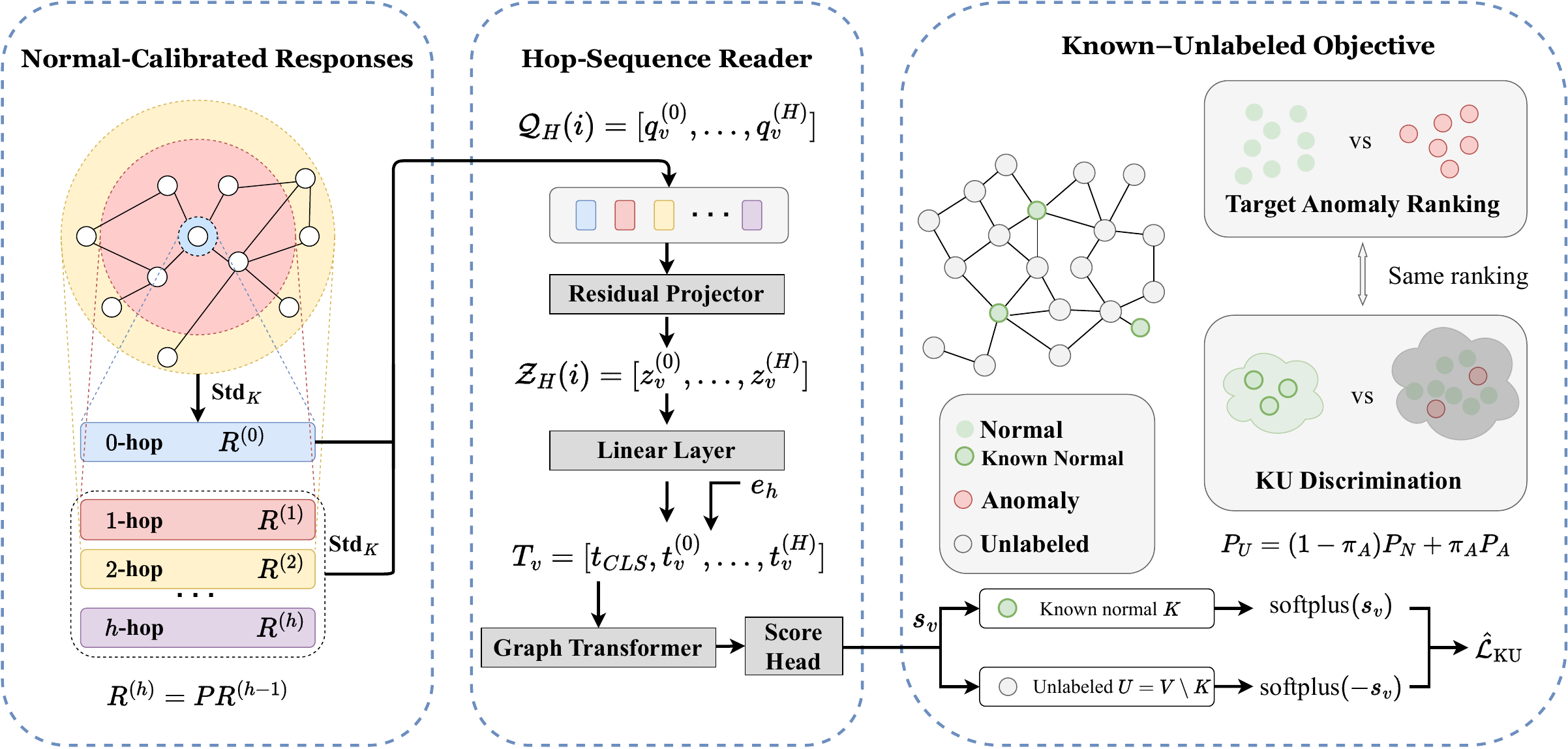}
\caption{Overview of KU-GAD. The attributed graph is partitioned into known
normal nodes $K$ and an unlabeled population $U$. Although individual labels in
$U$ are unknown, the population is an observed mixture of normal and anomalous
nodes. KU-GAD constructs normal-calibrated multi-hop graph responses, adaptively
aggregates information across propagation scales, and produces anomaly score
$s_v$ through direct known--unlabeled discrimination. Under representative
known-normal sampling, the corresponding population-optimal score preserves the
target anomaly ordering.}
\label{fig:framework}
\end{figure*}

To this end, we propose \emph{Known--Unlabeled Graph
Anomaly Detection} (\name{}), which realizes direct known--unlabeled discrimination over normal-relative multi-scale graph representations. 
Figure~\ref{fig:framework} summarizes the resulting framework.
Specifically, KU-GAD first constructs normal-calibrated multi-hop graph responses where node attributes are first expressed relative to the verified normal reference, and graph propagation then exposes neighborhood information over multiple depths.
Then, KU-GAD employs a hop-sequence Transformer to aggregate information across propagation scales and produce a unified node representation. The Transformer serves as a cross-scale evidence
fusion mechanism; the anomaly supervision itself comes from the observed known--unlabeled population contrast.
Finally, KU-GAD learns the resulting anomaly score by contrasting the
verified normal set $K$ with the complete unlabeled population $U$.

We evaluate KU-GAD on seven graph anomaly detection benchmarks. Under established
semi-supervised protocols, KU-GAD achieves strong overall performance against
existing methods. Controlled ablations examine the roles of calibration, graph
propagation, multi-scale retention, and adaptive aggregation, while sensitivity
analyses characterize the effects of normal-reference size and
representativeness.

Our contributions are summarized as follows:
\begin{enumerate}
    \item \textbf{A population view of anomaly-side information in
    semi-supervised GAD.}
    We revisit limited-normal GAD through the observed known--unlabeled
    population contrast and characterize its ranking implication: under
    representative normal sampling, the population-optimal discrimination score
    preserves the anomaly-to-normal likelihood-ratio ordering.

    \item \textbf{Known--unlabeled graph anomaly detection.}
    We propose KU-GAD, which realizes this supervision principle using
    normal-calibrated multi-hop graph responses and adaptive cross-scale
    aggregation, learning anomaly scores directly from known-normal and
    unlabeled population membership.

    \item \textbf{Extensive empirical evaluation.}
    Experiments on seven graph anomaly detection benchmarks demonstrate strong
    performance against representative methods. Ablation and sensitivity
    analyses further examine the proposed graph realization and characterize
    the effects of graph context and normal-reference quality.
\end{enumerate}

\section{Related Work}

\subsection{Graph Anomaly Detection with Limited Normal Supervision}

Graph anomaly detection has been studied through reconstruction-based,
one-class, self-supervised, generation-based, and discriminative paradigms.
Representative methods include reconstruction-based DOMINANT~\citep{ding2019dominant}
and AnomalyDAE~\citep{fan2020anomalydae}, one-class methods such as
OCGNN~\citep{wang2021ocgnn} and TAM~\citep{qiaoTruncatedAffinityMaximization2024},
and contrastive self-supervised methods such as CoLA~\citep{liu2022cola} and
ANEMONE~\citep{jin2021anemone}. These approaches highlight the roles of
representation learning and normality modeling in GAD.

Recent work more directly considers semi-supervised GAD with limited normal
supervision. RHO learns homophily-aware filters from available normal
labels~\citep{ai2025rho}; GGAD generates structure-aware pseudo anomalies
~\citep{qiao2024generative}; TAQ-GAD constructs pseudo-anomaly supervision from
topology-derived anomaly quantification~\citep{guo2026taqgad}; and GraphNC
calibrates a pre-trained detector through teacher-guided score alignment and
normal-node representation regularization~\citep{zeng2026graphnc}. KU-GAD uses
a different training signal by directly contrasting membership in the observed
known-normal and unlabeled populations.

\subsection{Learning from Normal and Unlabeled Populations}

Semi-supervised novelty detection studies a nominal sample together with a
possibly contaminated unlabeled population and reduces novelty detection to
discrimination between the two observed populations~\citep{blanchard2010semi}.
Related inlier-based outlier detection methods directly estimate density ratios
between inlier and contaminated test distributions
~\citep{hido2008inlier,hido2010statistical}, while probabilistic classification
provides a general connection between binary discrimination and density-ratio
estimation~\citep{menon2016linking}. Deep SVDD~\citep{ruff2018deep} and Deep
SAD~\citep{ruff2020deep} provide related one-class and semi-supervised anomaly
objectives, while DDAD exploits known-normal and unlabeled populations through
distributional discrepancy modeling~\citep{cai2022ddad}.

Positive--unlabeled (PU) learning instead seeks to recover a latent
positive--negative classifier from labeled positive and unlabeled data
~\citep{elkan2008learning,kiryo2017positive}. Graph PU methods such as
GPL~\citep{wu2024graphpu} and BLD~\citep{liang2025bld} extend this setting to
graph data under class-prior, heterophily, and label-disambiguation challenges.
KU-GAD differs in that it uses the two observed populations themselves as the
training contrast and targets the anomaly ordering induced by their density
ratio.
\section{Problem Formulation}
\label{sec:problem}

We consider an attributed graph
\[
G=(V,E,\mathbf X),
\qquad
\mathbf A\in\mathbb{R}^{N\times N},
\qquad
\mathbf X\in\mathbb{R}^{N\times F},
\]
where $V$ is the node set, $E$ is the edge set, $\mathbf A$ is the adjacency
matrix, $\mathbf X$ contains node attributes, $N=|V|$, and $F$ is the input
feature dimension. Let $K\subset V$ denote the set of known normal nodes and let
\[
U=V\setminus K
\]
denote the unlabeled target population. The identities of anomalous nodes in
$U$ are unavailable during training.

The model may use graph structure, node attributes, and $K/U$ membership, but it
does not access outcome labels in $U$ during representation construction,
optimization, configuration selection, or score generation. Ground-truth anomaly labels for nodes in $U$ are used only after model scores
are frozen for evaluation.

Our goal is to learn a scoring function
\[
s:V\rightarrow\mathbb{R},
\]
where larger values indicate greater anomalousness. Evaluation concerns the
ranking induced by these scores over nodes in $U$. A downstream application may
threshold the scores according to its inspection budget or error costs; no
fixed operating threshold is assumed in the benchmark setting considered here.
We train a single model on the fixed target graph and score nodes in $U$,
yielding a transductive node-ranking setting.

\section{KU-GAD}
\label{sec:method}

\subsection{Overview}
\label{sec:overview}

KU-GAD consists of three stages: constructing normal-relative multi-hop
representations, aggregating multi-scale anomaly-relevant evidence, and
optimizing a known--unlabeled discrimination objective whose population optimum
preserves the target anomaly ranking under representative normal sampling.
Specifically, the model calibrates node features using statistics from the
verified normal set, propagates the calibrated responses across multiple graph
hops, adaptively aggregates the resulting hop sequence, and produces a scalar
score trained by direct discrimination between $K$ and $U$.

Figure~\ref{fig:framework} summarizes the pipeline.
Section~\ref{sec:graph-responses} constructs the graph representations,
Section~\ref{sec:hop-reader} describes the multi-hop evidence encoder,
Section~\ref{sec:ku-objective} defines the training objective, and
Section~\ref{sec:population-ranking} formalizes its population ranking
interpretation.

\subsection{Normal-Calibrated Multi-Hop Anomaly Representations}
\label{sec:graph-responses}

To facilitate anomaly ranking under the KU objective, we first express node
features in a coordinate system defined by the verified normal set. For any
response matrix $\mathbf M$, we define
\begin{equation}
\operatorname{Std}_K(\mathbf M)=
\frac{\mathbf M-\boldsymbol{\mu}_K(\mathbf M)}
     {\max\!\left(\boldsymbol{\sigma}_K(\mathbf M),\varepsilon\right)},
\label{eq:k-standardization}
\end{equation}
where $\boldsymbol{\mu}_K(\mathbf M)$ and $\boldsymbol{\sigma}_K(\mathbf M)$
are the feature-wise mean and standard deviation over rows indexed by $K$, with
the maximum applied element-wise. The input response is
\[
\mathbf R^{(0)}=\operatorname{Std}_K(\mathbf X).
\]

\paragraph{Multi-hop graph propagation.}
Since anomalies may arise from neighborhood interactions, we propagate the
calibrated features across multiple graph hops to capture information at
different structural scales. With self-loops, let
$\mathbf P=\widetilde{\mathbf D}^{-1/2}(\mathbf A+\mathbf I)
\widetilde{\mathbf D}^{-1/2}$ denote the symmetrically normalized propagation
matrix. The undirected benchmarks use this form, while DGraph follows its
directed normalization described in Appendix~\ref{app:dgraph-protocol}.
Multi-hop responses are constructed as
\begin{equation}
\mathbf R^{(h)}=\mathbf P\mathbf R^{(h-1)}, \qquad h=1,\ldots,H.
\label{eq:hop-propagation}
\end{equation}

\paragraph{Hop-wise recalibration.}
Graph propagation generally changes the location and scale of the known-normal
responses, so each propagated representation is recalibrated against the same
normal reference:
\begin{equation}
\mathbf q_v^{(0)}=\mathbf R_v^{(0)},
\qquad
\mathbf q_v^{(h)}=\operatorname{Std}_K(\mathbf R^{(h)})_v,
\quad h=1,\ldots,H.
\label{eq:hop-recalibration}
\end{equation}
Input calibration defines normal-relative coordinates, while hop-wise
recalibration realigns these coordinates after graph propagation.

The resulting response sequence is
\[
\mathcal{Q}_H(v)=[\mathbf q_v^{(0)},\mathbf q_v^{(1)},\ldots,\mathbf q_v^{(H)}].
\]
Because the anomaly-relevant structural scale is generally unknown, we retain
responses from all propagation depths rather than collapsing them into a single
terminal representation.

\subsection{Multi-Hop Anomaly Evidence Encoder}
\label{sec:hop-reader}

The retained multi-hop responses can be viewed as a sequence of
anomaly-relevant evidence extracted from different graph contexts, requiring an
adaptive mechanism to determine their relative importance. We instantiate this
cross-scale aggregation with a tokenized graph-Transformer design, following
the general sequence pattern used by models such as
NAGphormer~\citep{chenNAGphormerTokenizedGraph2023}.

Each hop response is independently projected before aggregation, allowing
scale-specific information to be retained in a shared token space. We use a
residual projector
\[
\mathbf z_v^{(h)}
=
\mathbf W_h^{\mathrm{skip}}\mathbf q_v^{(h)}
+
\mathbf W_{h,2}
\operatorname{GELU}\!\left(\mathbf W_{h,1}\mathbf q_v^{(h)}+\mathbf b_{h,1}\right)
+\mathbf b_{h,2}.
\]
The projected responses are then mapped to the Transformer token space and
augmented with learnable hop embeddings:
\[
\mathbf t_v^{(h)}=\mathbf A_d\mathbf z_v^{(h)}+\mathbf e_h.
\]

For node $v$, the encoder receives
\[
\mathbf T_v=[\mathbf t_{\mathrm{CLS}},\mathbf t_v^{(0)},\ldots,\mathbf t_v^{(H)}],
\]
where $\mathbf t_{\mathrm{CLS}}$ is a learnable classification (CLS) token. We
adopt a pre-norm Transformer encoder to model dependencies among different
propagation scales and generate a unified node representation from multi-hop
evidence. Its CLS representation is mapped to a scalar score:
\begin{equation}
s_v
=
\mathbf w^\top
\operatorname{LN}\!\left(\operatorname{GT}(\mathbf T_v)_{\mathrm{CLS}}\right)+b,
\label{eq:score}
\end{equation}
where $\operatorname{LN}$ denotes layer normalization. Higher values of $s_v$
indicate greater anomalousness. The Transformer therefore serves as an adaptive
cross-scale evidence fusion mechanism; the anomaly supervision itself is
provided by the known--unlabeled objective below.

\subsection{Known--Unlabeled Discrimination Objective}
\label{sec:ku-objective}

Given the multi-scale graph representation, we optimize the model using
known--unlabeled discrimination, where the learned score is encouraged to
distinguish the verified normal population from the unlabeled target
population. Specifically, we minimize
\begin{equation}
\widehat{\mathcal{L}}_{\mathrm{KU}}
=
\frac{1}{2|K|}
\sum_{v\in K}
\operatorname{softplus}(s_v)
+
\frac{1}{2|U|}
\sum_{v\in U}
\operatorname{softplus}(-s_v),
\label{eq:ku-objective}
\end{equation}
where $\operatorname{softplus}(x)=\log(1+e^x)$. This is the balanced binary
logistic loss for discriminating known normal nodes from the unlabeled target
population. The two populations receive equal total weight despite the larger
size of $U$, and membership in $U$ denotes target-population membership rather
than a node-level anomaly label.

According to the population analysis in
Section~\ref{sec:population-ranking}, for a fixed representation and
representative normal sampling, the population-optimal solution of this
objective preserves the ordering induced by the anomaly-to-normal density
ratio. This provides a theoretical ranking interpretation for the learned
known--unlabeled discrimination score.

\subsection{Population Ranking Analysis}
\label{sec:population-ranking}

We now formalize the ranking interpretation of the known--unlabeled objective
introduced above. Let $\mathbf Z=\Phi(G,\mathbf X,v)\in\mathcal Z$ denote a
fixed induced representation. Let $P_N$, $P_A$, and $P_U$ denote the normal,
anomalous, and unlabeled populations in this representation space, with
densities satisfying
\begin{equation}
p_U(\mathbf z)=(1-\pi_A)p_N(\mathbf z)+\pi_Ap_A(\mathbf z),
\qquad 0<\pi_A<1.
\label{eq:mixture}
\end{equation}
When the known normal nodes are representative of the target normal population
$P_N$, the corresponding balanced population objective is
\begin{equation}
\mathcal L_{\mathrm{KU}}(s)
=
\frac{1}{2}\mathbb E_{\mathbf Z\sim P_N}\!\left[\operatorname{softplus}(s(\mathbf Z))\right]
+
\frac{1}{2}\mathbb E_{\mathbf Z\sim P_U}\!\left[\operatorname{softplus}(-s(\mathbf Z))\right].
\label{eq:population-ku}
\end{equation}
For an unrestricted score function on the common support, pointwise
minimization of Equation~\ref{eq:population-ku} gives
\begin{equation}
s^*(\mathbf z)=\log\frac{p_U(\mathbf z)}{p_N(\mathbf z)}.
\label{eq:ku-optimum}
\end{equation}
Balanced weighting makes this form exact; any fixed positive reweighting of the
two populations changes only the additive intercept and therefore leaves the
induced ranking unchanged.

\begin{populationproposition}[Population Ranking Equivalence]
\label{prop:population-ranking}
For a fixed induced representation, suppose the known normal nodes are
representative of the target normal population $P_N$. Then the population
minimizer satisfies
\[
s^*(\mathbf z)=\log\left[(1-\pi_A)+\pi_A\frac{p_A(\mathbf z)}{p_N(\mathbf z)}\right]
\]
almost everywhere on the common support. Consequently, for any two points
$\mathbf z$ and $\mathbf z'$ in that support,
\[
s^*(\mathbf z)>s^*(\mathbf z')
\quad\Longleftrightarrow\quad
\frac{p_A(\mathbf z)}{p_N(\mathbf z)}>
\frac{p_A(\mathbf z')}{p_N(\mathbf z')}.
\]
\end{populationproposition}

Proposition~\ref{prop:population-ranking} shows that the observed $K/U$
population contrast is sufficient to identify the target anomaly ordering at
the population level under representative normal sampling. It does not require
identifying individual anomalies in $U$ or estimating $\pi_A$. This
density-ratio relation is supported by classical analyses of semi-supervised
novelty detection and inlier-based outlier detection
~\citep{blanchard2010semi,hido2008inlier,hido2010statistical}.

\paragraph{What the observed supervision identifies.}
The result also provides a common view of alternative supervision sources. A
score determined only by the normal distribution cannot, in general, determine
the anomaly likelihood-ratio ordering for every possible $P_A$: the same $P_N$
can be paired with different anomaly distributions that induce conflicting
rankings. A synthesized anomaly distribution $Q_A$ supplies additional
anomaly-side information, but its induced ordering depends on how
$q_A/p_N$ relates to the target ratio $p_A/p_N$. By contrast, the observed
target population satisfies the mixture relation above, which directly aligns
the $P_U/P_N$ ordering with the target anomaly ordering when the normal reference
is representative. Formal constructions for the normal-only and proxy cases
are provided in Appendix~\ref{app:alternative-objectives}.

This is a population statement for a fixed representation. Finite normal data,
reference bias, graph-dependent representation learning, and optimization can
affect how closely the implemented model follows this ordering; the experiments
and Appendix~\ref{app:ku-theory} examine these finite-model effects.

\section{Experiments}
\label{sec:experiments}

\subsection{Experimental Setup}
\label{sec:exp-setup}

\paragraph{Datasets and baselines.}
We evaluate KU-GAD on seven node-level graph anomaly detection benchmarks:
Amazon~\citep{dou2020camouflaged}, Photo~\citep{mcauley2015image},
Elliptic~\citep{weber2019anti}, T-Finance~\citep{tang2022rethinking}, Tolokers
and Questions~\citep{platonov2023critical}, and DGraph~\citep{huang2022dgraph}.
We compare against representative GAD baselines reported by
RHO~\citep{ai2025rho} and include GraphNC~\citep{zeng2026graphnc} on overlapping
datasets. Dataset statistics, preprocessing, and protocol boundaries are given in
Appendix~\ref{app:dataset-protocols}.

\paragraph{Evaluation protocol.}
We report AUROC and AUPRC under established semi-supervised GAD protocols;
metric details are in Appendix~\ref{app:metrics}. Following
GGAD~\citep{qiao2024generative} and RHO~\citep{ai2025rho}, we construct $K$
using the 15\% candidate-budget protocol. For Amazon, Photo, Elliptic,
T-Finance, Tolokers, and Questions, the complete $U=V\setminus K$ is used for
training and scoring; DGraph follows Appendix~\ref{app:dgraph-protocol}.
Ground-truth anomaly labels for nodes in $U$ are used only after model scores
are frozen.

\paragraph{Configuration and implementation.}
Training and configuration selection do not access anomaly outcomes.
Propagation depth and optimizer checkpoint step are selected using held-out $K/U$
membership; details are in Appendix~\ref{app:selector-protocol}. Unless
otherwise specified, KU-GAD uses $d=32$, AdamW with weight decay $10^{-4}$,
learning rate $3\times10^{-4}$, batch size 4096, and
$\varepsilon=10^{-6}$. Further implementation and reference-budget details are
provided in the appendix.

\begin{table*}[t]
\centering
\tablefont
\setlength{\tabcolsep}{4.5pt}
\renewcommand{\arraystretch}{1.0}
\textbf{AUROC}\\[2pt]
\begin{tabular}{lccccccc}
\toprule
\textbf{Method} & \textbf{Amazon} & \textbf{Photo} & \textbf{Elliptic} & \textbf{T-Finance} & \textbf{Tolokers} & \textbf{Questions} & \textbf{DGraph} \\
\midrule
DOMINANT   & 0.8867 & 0.5314 & 0.3256 & 0.6167 & 0.5121 & 0.5454 & 0.5851 \\
AnomalyDAE & 0.9171 & 0.5272 & 0.5409 & 0.6027 & 0.6074 & 0.5347 & 0.5866 \\
TAM        & 0.8405 & 0.6013 & 0.4150 & 0.5923 & 0.4847 & 0.5222 & -- \\
\cmidrule{1-8}
AEGIS      & 0.7593 & 0.5936 & 0.5132 & 0.6728 & 0.4451 & 0.5344 & 0.4450 \\
GAAN       & 0.6531 & 0.4355 & 0.2724 & 0.3636 & 0.3578 & 0.4840 & -- \\
GGAD       & \underline{0.9443} & 0.6476 & 0.7290 & 0.8228 & 0.5340 & 0.5122 & 0.5943 \\
\cmidrule{1-8}
OCGNN      & 0.8810 & 0.6461 & 0.2881 & 0.5742 & 0.4803 & 0.5578 & -- \\
GCN        & 0.7345 & 0.5727 & 0.6463 & 0.7262 & 0.4954 & 0.4556 & 0.5112 \\
BWGNN      & 0.8312 & 0.6861 & 0.7241 & 0.7683 & 0.5821 & 0.5740 & 0.4958 \\
PMP        & 0.8329 & 0.5844 & 0.5617 & 0.8321 & 0.5815 & 0.5790 & 0.5376 \\
CONSISGAD  & 0.8715 & 0.5859 & 0.7354 & 0.8277 & 0.5974 & 0.5737 & 0.5735 \\
RHO        & 0.9302 & 0.7129 & \underline{0.8509} & \underline{0.8623} & 0.6255 & \underline{0.5833} & \underline{0.6033} \\
GraphNC
           & \textbf{0.9613} & \underline{0.7693} & -- & 0.8340 & \underline{0.6505} & -- & -- \\
\cmidrule{1-8}
\textbf{\name} & 0.9046 & \textbf{0.9492} & \textbf{0.9068} & \textbf{0.8901} & \textbf{0.7345} & \textbf{0.5843} & \textbf{0.7477} \\
\bottomrule
\end{tabular}
\\[8pt]
\tablefont
\setlength{\tabcolsep}{4.5pt}
\renewcommand{\arraystretch}{1.0}
\textbf{AUPRC}\\[2pt]
\begin{tabular}{lccccccc}
\toprule
\textbf{Method} & \textbf{Amazon} & \textbf{Photo} & \textbf{Elliptic} & \textbf{T-Finance} & \textbf{Tolokers} & \textbf{Questions} & \textbf{DGraph} \\
\midrule
DOMINANT   & 0.7289 & 0.1238 & 0.0652 & 0.0542 & 0.2217 & 0.0314 & 0.0076 \\
AnomalyDAE & 0.7748 & 0.1177 & 0.0949 & 0.0538 & 0.2697 & 0.0317 & 0.0071 \\
TAM        & 0.5183 & 0.1087 & 0.0552 & 0.0551 & 0.2178 & 0.0391 & -- \\
\cmidrule{1-8}
AEGIS      & 0.2616 & 0.1110 & 0.0912 & 0.0685 & 0.1943 & 0.0313 & 0.0058 \\
GAAN       & 0.0856 & 0.0768 & 0.0611 & 0.0324 & 0.1693 & 0.0359 & -- \\
GGAD       & \underline{0.7922} & 0.1442 & 0.2425 & 0.1825 & 0.2502 & 0.0349 & \underline{0.0082} \\
\cmidrule{1-8}
OCGNN      & 0.7538 & 0.1501 & 0.0640 & 0.0492 & 0.2138 & 0.0354 & -- \\
GCN        & 0.1617 & 0.1257 & 0.1176 & 0.1387 & 0.2351 & 0.0405 & 0.0040 \\
BWGNN      & 0.3797 & 0.2202 & 0.1869 & 0.1436 & 0.2687 & 0.0410 & 0.0041 \\
PMP        & 0.3582 & 0.1254 & 0.1006 & 0.4084 & 0.2939 & 0.0383 & 0.0046 \\
CONSISGAD  & 0.6523 & 0.1319 & 0.1765 & 0.4152 & 0.3059 & 0.0424 & 0.0050 \\
RHO        & 0.7879 & 0.2337 & \underline{0.5095} & \underline{0.4893} & \underline{0.3256} & \underline{0.0430} & 0.0059 \\
GraphNC
           & \textbf{0.8403} & \underline{0.3561} & -- & 0.3667 & 0.3082 & -- & -- \\
\cmidrule{1-8}
\textbf{\name} & 0.7393 & \textbf{0.8059} & \textbf{0.7691} & \textbf{0.7100} & \textbf{0.4354} & \textbf{0.0545} & \textbf{0.0341} \\
\bottomrule
\end{tabular}%
\caption{AUROC and AUPRC on seven graph anomaly detection benchmarks. Baseline results are taken from RHO~\citep{ai2025rho} under its reported protocols, with GraphNC results taken from its original paper~\citep{zeng2026graphnc}. Best results are boldfaced and second-best results are underlined; ``--'' denotes an unavailable result. Metric implementation details are provided in Appendix~\ref{app:metrics}.}
\label{tab:main-results}
\end{table*}

\subsection{Overall Performance}
\label{sec:overall-performance}

Table~\ref{tab:main-results} compares KU-GAD with existing graph anomaly detection methods on the adopted benchmark suite. KU-GAD outperforms the compared methods on five of the six primary datasets in both AUROC and AUPRC. The improvements are particularly pronounced on Photo,
Elliptic, T-Finance, and Tolokers, especially in AUPRC, whereas Questions shows
a more modest gain. Amazon remains the exception, where GraphNC achieves the
strongest reported result. KU-GAD also achieves strong performance on DGraph.
Because DGraph follows a distinct published evaluation protocol, we report its
protocol details separately in Appendix~\ref{app:dgraph-protocol}.

\subsection{Ablation Study}
\label{sec:ablation}

We next evaluate the major design choices in KU-GAD. We ablate normal
calibration, graph propagation, retention of multiple propagation scales, and
adaptive aggregation, and include a permuted-graph control to distinguish useful
graph propagation from arbitrary propagation. For each dataset, all variants use the frozen KU-GAD split, optimizer profile, and checkpoint step; the selected
propagation depth is kept fixed except for the explicit $H=0$ intervention.
No anomaly labels are used to re-select configurations for individual variants.

\paragraph{Variants.}
\textit{No calibration} removes both input calibration and hop-wise
recalibration. \textit{No propagation} sets $H=0$ and uses only the input
response. \textit{Permuted graph} uses
$\mathbf A_{\mathrm{perm}}=\boldsymbol{\Pi}\mathbf A\boldsymbol{\Pi}^\top$, where $\boldsymbol{\Pi}$ is a permutation matrix, while leaving node attributes, $K/U$
membership, and evaluation identities unchanged; the graph remains isomorphic
to the original while nodes are assigned to different graph positions.
\textit{Terminal hop only} retains only the response at the selected maximum
propagation depth. \textit{Simple aggregation} replaces adaptive aggregation
over hop responses with their mean. Complete implementation details are provided in
Appendix~\ref{app:sensitivity}.

\begin{table*}[t]
\centering
\scriptsize
\setlength{\tabcolsep}{3.2pt}
\renewcommand{\arraystretch}{1.05}
\begin{tabular}{l*{4}{cc}}
\toprule
& \multicolumn{2}{c}{\textbf{Amazon}}
& \multicolumn{2}{c}{\textbf{Photo}}
& \multicolumn{2}{c}{\textbf{T-Finance}}
& \multicolumn{2}{c}{\textbf{Tolokers}} \\
\cmidrule(lr){2-3}\cmidrule(lr){4-5}\cmidrule(lr){6-7}\cmidrule(lr){8-9}
\textbf{Variant}
& \textbf{AUROC} & \textbf{AUPRC}
& \textbf{AUROC} & \textbf{AUPRC}
& \textbf{AUROC} & \textbf{AUPRC}
& \textbf{AUROC} & \textbf{AUPRC} \\
\midrule
Full KU-GAD
& \underline{0.905} & \underline{0.739}
& \textbf{0.949} & \textbf{0.806}
& \textbf{0.890} & \textbf{0.710}
& \textbf{0.735} & \textbf{0.435} \\
No calibration
& 0.848 & 0.651
& 0.722 & 0.232
& 0.772 & 0.188
& \underline{0.723} & 0.419 \\
No propagation ($H=0$)
& \textbf{0.933} & \textbf{0.835}
& 0.672 & 0.189
& 0.524 & 0.051
& 0.702 & 0.381 \\
Permuted graph
& 0.855 & 0.515
& 0.590 & 0.139
& 0.521 & 0.056
& 0.638 & 0.327 \\
Terminal hop only
& 0.757 & 0.227
& 0.899 & 0.666
& 0.877 & \underline{0.675}
& 0.683 & 0.392 \\
Simple aggregation
& 0.855 & 0.430
& \underline{0.923} & \underline{0.705}
& \underline{0.881} & 0.515
& 0.720 & \underline{0.422} \\
\bottomrule
\end{tabular}
\caption{Controlled ablation of KU-GAD on four shared-protocol
datasets. Values are five-seed means; best results are boldfaced and second-best
results are underlined. Complete results are provided in
Appendix~\ref{app:sensitivity}.}
\label{tab:main-ablation}
\end{table*}

Table~\ref{tab:main-ablation} validates the effectiveness of the overall
KU-GAD design. The full model achieves the best performance in six of the eight comparisons and ranks second in the remaining two.
Removing calibration causes substantial degradation on Amazon, Photo, and
T-Finance, while retaining only the terminal hop or replacing adaptive
aggregation with a simple mean generally reduces performance. These results
support the complementary roles of normal calibration, multi-hop responses,
and adaptive aggregation in constructing effective representations for the
known--unlabeled objective.

Graph propagation provides particularly large gains on Photo and T-Finance
and also improves Tolokers. Amazon is the notable exception, where the H=0 variant performs best, consistent with a feature-dominant regime in which neighborhood propagation provides limited marginal benefit.

The permuted-graph control further verifies that the gains from propagation
are tied to the observed graph rather than to propagation itself. On Photo,
T-Finance, and Tolokers, replacing the original graph assignment with an
isomorphic permutation substantially reduces performance, with the permuted
variant performing at or below $H=0$. Overall, these results validate the
proposed representation design and show that, when propagation is beneficial,
its gains are not reproduced by arbitrary graph propagation.

\begin{figure}[t]
    \centering
    \includegraphics[width=0.85\linewidth]{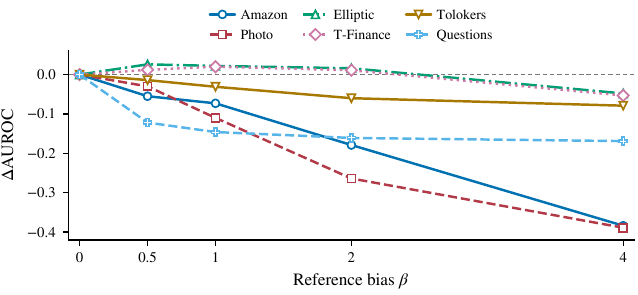}
    \caption{Sensitivity to reference-selection bias. Curves show the change in
    five-seed mean AUROC relative to the unbiased $\beta=0$ setting. Larger
    $\beta$ increasingly concentrates the known-normal reference.}
    \label{fig:reference-bias}
\end{figure}

\subsection{Sensitivity to Reference Bias}
\label{sec:reference-bias}

The population analysis assumes that the known normal set is representative of
target normality. We test the practical importance of this condition with a
controlled selection-bias intervention. For each dataset, we construct a
normal-only score $r_v$ from the first principal component (PC1) of the eligible
normal candidates and sample the known normal set with weights
\[
w_v(\beta)\propto \exp(\beta r_v),
\qquad \beta\in\{0,0.5,1,2,4\}.
\]
Here $\beta=0$ is the unbiased baseline, while larger $\beta$ increasingly
concentrates the known-normal sample. All bias levels share the same frozen
configuration and evaluation protocol. Labels are used only to construct the
controlled intervention and fixed evaluation population; the model receives
only the selected set $K$.

Figure~\ref{fig:reference-bias} shows that severe reference bias materially
degrades anomaly ranking. Amazon and Photo are particularly sensitive, while
Elliptic and T-Finance tolerate mild bias before degrading under stronger
selection shifts. Complete AUROC/AUPRC statistics and matched-seed analysis are reported
in Appendix~\ref{app:reference-bias}.

These results empirically support representative normal sampling as an
important condition for the finite KU-GAD model, consistent with the
reference-shift analysis in Appendix~\ref{app:ku-theory}.

\section{Conclusion}

We studied semi-supervised GAD from the observation that the absence of anomaly
labels does not imply the absence of anomaly-side information. Although
individual nodes in $U$ are unlabeled, the observed unlabeled population is
anomaly-bearing. Under representative normal sampling, direct
known--unlabeled discrimination therefore induces the target anomaly ordering
at the population level.

Based on this result, KU-GAD combines normal-relative calibration, multi-hop
graph responses, and a hop-sequence reader with the known--unlabeled objective.
Experiments on seven graph anomaly detection benchmarks demonstrate strong
performance under established semi-supervised protocols, while ablation and sensitivity studies validate the proposed design and clarify the role of the normal reference. The current study focuses on transductive node
anomaly detection; extending KU-GAD toward inductive settings and stronger
finite-sample guarantees remains an important direction for future work.

\label{paper:main-text-end}
\subsection*{AI use statement}
Generative AI tools were used to assist literature retrieval, research
brainstorming and experimental design, refinement and presentation of
mathematical arguments, implementation and research-workflow tasks, and drafting
and polishing manuscript text. All AI-assisted mathematical claims,
experimental designs, implementations, citations, and reported results were
reviewed and verified by the authors, who take responsibility for the final
content of the submission.

\subsection*{Ethics statement}
This study uses established public graph benchmarks and does not collect new
personal data, contact individuals, or make decisions about real people. Under the canonical benchmark protocol, benchmark normal labels are used to
construct the verified-normal set $K$; training and per-run configuration then
use $K/U$ membership without anomaly outcomes in $U$, which are introduced only
after score freezing for evaluation. Controlled and oracle diagnostics
explicitly use labels to construct interventions or fixed evaluation
populations and are not part of the canonical training procedure. The results
should therefore be interpreted as methodological benchmark evidence rather
than deployment guidance for high-stakes decisions.

\subsection*{Reproducibility statement}
The appendix records the dataset profiles, split construction, metric
implementation, DGraph protocol boundary, label-free configuration procedure,
and sensitivity analyses used in this study. Public datasets are identified by their original citations, and all
reported KU-GAD results use the score direction and evaluation populations
described in the manuscript. The official project repository is available at
\url{https://github.com/Sen-Yao/KU-GAD}. Code and experimental configurations
are being prepared for public release.

\section*{Acknowledgments}
This work is supported by the National Natural Science Foundation of China (62676164).

\bibliography{iclr2027_conference}
\bibliographystyle{iclr2027_conference}

\newpage

\appendix
\section{Population Analysis of Known--Unlabeled Discrimination}
\label{app:ku-theory}

\subsection{Scope and Distributional Assumptions}

We condition on a fixed attributed graph and view each population distribution
as induced by drawing a node index from the corresponding node population and
then applying a fixed representation $\mathbf Z=\Phi(G,\mathbf X,v)$. This construction does
not require graph nodes to be independent. Let $P_N$, $P_A$, and $P_U$ be
probability measures on $(\mathcal{Z},\mathcal{F})$ dominated by a common
measure $\mu$, with densities $p_N$, $p_A$, and $p_U$. We analyze the common
support
\[
\Omega=\{\mathbf z:p_N(\mathbf z)>0,\ p_U(\mathbf z)>0\}.
\]
The target mixture is
\[
P_U=(1-\pi_A)P_N+\pi_AP_A,
\qquad 0<\pi_A<1.
\]
The population result assumes that the finite known normal set $K$ is
representative of $P_N$. This population assumption is distinct from the finite
sampling process used to construct $K$ in the experiments.

\subsection{Proof of Population Ranking Equivalence}
\label{app:population-proof}

For a fixed $\mathbf z\in\Omega$, the integrand of Equation~\ref{eq:population-ku}, up
to the common measure $\mu$, is
\[
\ell_{\mathbf z}(t)
=\frac{p_N(\mathbf z)}{2}\log(1+e^t)
+\frac{p_U(\mathbf z)}{2}\log(1+e^{-t}).
\]
Its first and second derivatives are
\[
\ell_{\mathbf z}'(t)=\frac{p_N(\mathbf z)e^t-p_U(\mathbf z)}{2(1+e^t)},
\qquad
\ell_{\mathbf z}''(t)=\frac{[p_N(\mathbf z)+p_U(\mathbf z)]e^t}{2(1+e^t)^2}>0.
\]
The integrand is therefore strictly convex, and its unique minimizer satisfies
$e^t=p_U(\mathbf z)/p_N(\mathbf z)$. Pointwise minimization yields
\[
s^*(\mathbf z)=\log\frac{p_U(\mathbf z)}{p_N(\mathbf z)}.
\]
For class weights $w_N,w_U>0$, the same calculation adds the intercept
$\log(w_U/w_N)$ and leaves pairwise orderings unchanged.

Substituting the target mixture gives
\[
s^*(\mathbf z)=g_{\pi_A}\!\left(\frac{p_A(\mathbf z)}{p_N(\mathbf z)}\right),
\qquad
g_{\pi_A}(t)=\log[(1-\pi_A)+\pi_At].
\]
Because
\[
g_{\pi_A}'(t)=\frac{\pi_A}{(1-\pi_A)+\pi_At}>0,
\]
for any $\mathbf z,\mathbf z'\in\Omega$,
\[
s^*(\mathbf z)>s^*(\mathbf z')
\quad\Longleftrightarrow\quad
\frac{p_A(\mathbf z)}{p_N(\mathbf z)}>\frac{p_A(\mathbf z')}{p_N(\mathbf z')}.
\]
Thus the two scores have the same strict ordering and the same ties. The
ordering does not require estimating $\pi_A$, although small anomaly prevalence
can compress finite score differences. This is a population statement in the
fixed representation space, not a calibrated estimate of the anomaly posterior.
\hfill$\square$

\subsection{Identifiability under Alternative Supervision}
\label{app:alternative-objectives}

\paragraph{Normality underidentification.}
Consider a representation space with two points $\mathbf z_1,\mathbf z_2$ and a fixed normal
distribution with masses $n_1,n_2>0$. Any scoring rule determined solely by
$P_N$ returns two fixed values $t_1,t_2$. If $t_1\geq t_2$, choose a constant
$0<c<1$ and define an anomaly distribution through
\[
\frac{p_A(\mathbf z_1)}{p_N(\mathbf z_1)}=c,
\qquad
\frac{p_A(\mathbf z_2)}{p_N(\mathbf z_2)}=\frac{1-n_1c}{n_2}.
\]
The second ratio is greater than one and therefore greater than $c$, while
$n_1c+n_2(1-n_1c)/n_2=1$ ensures that $P_A$ is a valid distribution. The desired
anomaly ordering ranks $\mathbf z_2$ above $\mathbf z_1$, contradicting the normal-only order.
If $t_1<t_2$, the symmetric construction reverses the contradiction. Hence no
score determined by $P_N$ alone recovers the anomaly likelihood-ratio ordering
for every possible $P_A$. Extra assumptions or side information can make a
particular normality objective effective, but that information is not identified
by $P_N$ itself. \hfill$\square$

\paragraph{Proxy ranking condition.}
Let $Q_A$ be a synthesized anomaly distribution with density $q_A$. Balanced
discrimination between $P_N$ and $Q_A$ yields
\[
s_Q^*(\mathbf z)=\log\frac{q_A(\mathbf z)}{p_N(\mathbf z)}.
\]
This objective preserves the strict target anomaly ordering exactly when, for
all evaluated $\mathbf z,\mathbf z'$, it satisfies
\[
\frac{p_A(\mathbf z)}{p_N(\mathbf z)}>\frac{p_A(\mathbf z')}{p_N(\mathbf z')}
\quad\Longleftrightarrow\quad
\frac{q_A(\mathbf z)}{p_N(\mathbf z)}>\frac{q_A(\mathbf z')}{p_N(\mathbf z')}.
\]
Equivalently, on the realized likelihood-ratio range, $q_A/p_N$ must be an
order-preserving transform of $p_A/p_N$. A pseudo-anomaly mechanism may encode
useful structural priors or improve finite-sample optimization, but proxy
discrimination alone does not establish this ordering condition.

\subsection{Reference Shift and the Finite Implementation}

When the known normal set is selected from a biased population, let $P_K$
denote the population represented by that sampling mechanism, with density
$p_K$. The population discriminator then targets
\[
\log\frac{p_U(\mathbf z)}{p_K(\mathbf z)}
=
\log\frac{p_U(\mathbf z)}{p_N(\mathbf z)}
+
\log\frac{p_N(\mathbf z)}{p_K(\mathbf z)}.
\]
The first term is a strictly increasing transform of $p_A/p_N$, while the
second can alter pairwise orderings whenever the known normal sampling mechanism
is not representative of target normality. This decomposition identifies
reference shift as a practical failure mode for the finite model.

The implemented model introduces additional finite effects. It uses empirical
calibration statistics estimated from the same finite $K$, learns graph-dependent
representations, and minimizes an empirical objective within a restricted neural
function class using nonconvex optimization. Consequently, the population
derivation does not by itself prove convergence of the end-to-end score under
finite $K$, graph dependence, representation error, regularization, or
optimization error. The sensitivity analyses below characterize parts of this
empirical gap without turning the population result into a consistency theorem.

\subsection{Effect of Graph Propagation on Known-Normal Calibration}
\label{app:prop-calibration}

The first calibration stage places the input response in a coordinate system
whose feature-wise empirical mean over $K$ is zero and whose nondegenerate
feature-wise empirical variance is one. This property is not generally invariant
to graph propagation. Define
\[
m_K(\mathbf M)=\frac{1}{|K|}\mathbf{1}_K^{\top}\mathbf M.
\]
Input calibration gives $m_K(\mathbf R^{(0)})=\mathbf 0$, whereas after $h$ propagation steps,
\[
m_K(\mathbf R^{(h)})
=\frac{1}{|K|}\mathbf{1}_K^{\top}\mathbf P^h\mathbf R^{(0)}.
\]
There is no general reason for this quantity to remain zero because $\mathbf P^h$ mixes
responses according to node-dependent neighborhoods; equivalently, the left
action of $\mathbf{1}_K^{\top}\mathbf P^h$ need not preserve the subspace centered over
$K$. The feature-wise covariance is likewise altered by this mixing, so unit
scale on $K$ is not generally preserved either.

This observation motivates aligning propagated responses before comparing or
combining different hops.

\section{Dataset Profiles and Protocol Boundaries}
\label{app:dataset-protocols}

The seven benchmarks cover recommendation, fraud, anti-money-laundering, financial,
and heterophily settings with substantially different scales and attribute spaces.
Table~\ref{tab:dataset-profiles} records a bounded profile of the exact loader artifacts
used by the adopted main-table sweep. The edge column reports the number of nonzero
entries in the loader adjacency; it is therefore not necessarily the number of undirected
edges in a source release.

\begin{table}[t]
\centering
\scriptsize
\setlength{\tabcolsep}{2.7pt}
\renewcommand{\arraystretch}{1.08}
\begin{tabular}{lrrrll}
\toprule
\textbf{Dataset} & $|V|$ & $\operatorname{nnz}(\mathbf A)$ & $F$ & \textbf{Role} & \textbf{Labels} \\
\midrule
Amazon & 11,944 & 8,796,784 & 25 & fraud & $0/1$ \\
Photo & 7,535 & 238,163 & 745 & recommendation & $0/1$ \\
Elliptic & 46,564 & 73,248 & 93 & AML & $0/1$ \\
T-Finance & 39,357 & 42,445,086 & 10 & finance & $0/1$ \\
Tolokers & 11,758 & 530,758 & 8 & heterophily & $0/1$ \\
Questions & 48,921 & 202,461 & 8 & heterophily & $0/1$ \\
DGraph & 3,700,550 & 4,300,999 & 17 & finance & $0/1$ target; $2/3$ background \\
\bottomrule
\end{tabular}
\caption{Bounded profiles of the exact dataset artifacts used in the main-table protocol. $F$ is the input feature dimension after loader conversion and before K-fitted response standardization. The roles refer to the benchmark domains in the cited sources; AML denotes anti-money laundering, and the DGraph background labels are not outcome classes in the main-table metric population.}
\label{tab:dataset-profiles}
\end{table}

Amazon is the camouflaged-fraud graph~\citep{dou2020camouflaged}, Photo is an
image-based recommendation graph~\citep{mcauley2015image}, Elliptic is a Bitcoin
anti-money-laundering transaction graph~\citep{weber2019anti}, and T-Finance is a
financial transaction benchmark~\citep{tang2022rethinking}. Tolokers and Questions are
heterophily benchmarks~\citep{platonov2023critical}. The loader applies project
row-normalization to Amazon, Elliptic, and T-Finance, while Photo, Tolokers, Questions,
and DGraph retain their raw attributes. The evaluated Elliptic label array contains only
$0/1$; no separate unknown label is consumed by this loader.

\subsection{Shared Semi-supervised Construction}
\label{app:shared-protocol}

For each dataset and split seed, the loader first forms a deterministic random ordering of
the eligible split pool $\mathcal{P}_s$ and takes the first
$\lfloor 0.15|\mathcal{P}_s|\rfloor$ candidates. It then retains only candidates with
benchmark label $0$ as the known-normal reference set $K$; the remaining nodes form
$U=V\setminus K$. Thus, $15\%$ is a candidate-prefix budget, not a claim that exactly
$15\%$ of all normal nodes are sampled. The size of $K$ can vary across seeds. The model uses the graph, attributes, and $K/U$ membership during training;
outcome labels for nodes in $U$ are joined only after scores are frozen. A higher score always denotes
a more anomalous node. The main-table runs use seeds $0,\ldots,4$ and the metric implementation
described in Appendix~\ref{app:metrics}.

\subsection{Evaluation Metrics}
\label{app:metrics}

All anomaly metrics are computed only after the model scores are frozen, with
larger scores denoting greater anomalousness. AUROC is the area under the
receiver-operating-characteristic curve over the stated evaluation population.
For AUPRC, we construct the empirical precision--recall curve by sweeping score
thresholds and compute its area by trapezoidal integration. This matches the
AUPRC convention used by RHO in the reported benchmark comparison. Trapezoidal
AUPRC is distinct from step-wise average precision (AP); whenever AP appears in
an appendix diagnostic, it is labeled explicitly and is not substituted for the
main AUPRC metric.

\subsection{DGraph-specific Protocol and Comparison Boundary}
\label{app:dgraph-protocol}

DGraph is the protocol exception in the main table. The loader uses the DGraph target-node
pool ($y\in\{0,1\}$) as the eligible split pool for constructing the 15\% candidate
prefix, retains only $y=0$ candidates in $K$, and leaves the $y=2/3$ background nodes in
the full graph and in the $U$-side training risk. The main-table score population is then
filtered after score freezing to $U\cap\{y\in\{0,1\}\}$, with $y=0$ treated as normal
and $y=1$ as anomalous. The official DGraph train/validation/test masks are recorded in
the source artifact but are not used as the main-table split masks. The main-table graph
mode is directed; it is not silently symmetrized.

Accordingly, KU-GAD is evaluated on DGraph with a directed,
background-retaining training graph and a target-only score population. The RHO
entry in Table~\ref{tab:main-results} is taken from its published benchmark
results, so the DGraph column is interpreted as a reported-protocol comparison
rather than a matched reimplementation.

\section{Additional Ablations and Sensitivity Analyses}
\label{app:sensitivity}

For completeness, Table~\ref{tab:full-ablation} reports the main ablation
across all six shared-protocol datasets. Additional analyses below further
examine calibration, the sequence reader, and normal-reference sensitivity.

\begin{table}[t]
\centering
\scriptsize
\setlength{\tabcolsep}{3.3pt}
\renewcommand{\arraystretch}{1.02}
\begin{tabular}{lcccccc}
\toprule
\textbf{Variant} & \textbf{Amazon} & \textbf{Photo} & \textbf{Elliptic} &
\textbf{T-Finance} & \textbf{Tolokers} & \textbf{Questions} \\
\midrule
Full KU-GAD
& 0.905/0.739 & 0.949/0.806 & 0.907/0.769
& 0.890/0.710 & 0.735/0.435 & 0.584/0.055 \\
No calibration
& 0.848/0.651 & 0.722/0.232 & 0.907/0.805
& 0.772/0.188 & 0.723/0.419 & 0.618/0.062 \\
No propagation ($H=0$)
& 0.933/0.835 & 0.672/0.189 & 0.907/0.769
& 0.524/0.051 & 0.702/0.381 & 0.584/0.072 \\
Permuted graph
& 0.855/0.515 & 0.590/0.139 & --
& 0.521/0.056 & 0.638/0.327 & 0.545/0.046 \\
Terminal hop only
& 0.757/0.227 & 0.899/0.666 & 0.907/0.769
& 0.877/0.675 & 0.683/0.392 & 0.545/0.046 \\
Simple aggregation
& 0.855/0.430 & 0.923/0.705 & 0.598/0.132
& 0.881/0.515 & 0.720/0.422 & 0.585/0.053 \\
\bottomrule
\end{tabular}
\caption{Complete ablation results on the six shared-protocol datasets.
Each entry reports five-seed mean AUROC/AUPRC. For \textit{Permuted graph},
five deterministic permutations are averaged within each seed; Elliptic is
omitted because its selected model uses $H=0$.}
\label{tab:full-ablation}
\end{table}
\subsection{Detailed Calibration Ablation}
\label{app:calibration-ablation}

The main ablation removes both calibration stages together. To separate their
roles, we additionally evaluate the $2\times2$ combination of input calibration
before propagation and hop-wise recalibration after propagation on three
representative multi-hop benchmarks.

\begin{table}[t]
\centering
\scriptsize
\setlength{\tabcolsep}{4.0pt}
\renewcommand{\arraystretch}{1.0}
\begin{tabular}{lccc}
\toprule
\textbf{Setting} & \textbf{Photo} & \textbf{T-Finance} & \textbf{Tolokers} \\
\midrule
Full & 0.949/0.806 & 0.890/0.710 & 0.735/0.435 \\
Input only & 0.941/0.759 & 0.703/0.094 & 0.735/0.428 \\
Hop only & 0.904/0.681 & 0.896/0.724 & 0.720/0.424 \\
None & 0.722/0.232 & 0.772/0.188 & 0.723/0.419 \\
\bottomrule
\end{tabular}
\caption{Five-seed mean AUROC/AUPRC for the two calibration stages. ``Input''
denotes standardization before propagation and ``Hop'' denotes recalibration of
nonzero-hop responses.}
\label{tab:calibration-ablation}
\end{table}

Table~\ref{tab:calibration-ablation} separates the contributions of the two
calibration stages. Photo benefits from retaining both calibration stages, while T-Finance benefits
especially from hop-wise recalibration. Tolokers changes only modestly across
the calibrated variants. Overall, the two stages provide complementary ways of
maintaining a useful normal reference across propagation.

\subsection{Reader Implementation Analysis}
\label{app:reader-ablation}

We next test whether KU-GAD depends sensitively on two implementation choices in
the sequence reader. The \emph{No CLS} variant removes the CLS token and mean
pools the Transformer outputs over hop tokens before applying the score head.
The \emph{No hop embedding} variant retains the CLS reader but removes the
learnable hop-identity embeddings. All other dataset-specific configurations
remain fixed. The experiment covers six datasets, three reader arms, and five
seeds, for 90 trials in total.

\begin{table}[t]
\centering
\footnotesize
\setlength{\tabcolsep}{6pt}
\renewcommand{\arraystretch}{1.02}
\textbf{AUROC}\\[2pt]
\begin{tabular}{lccc}
\toprule
\textbf{Dataset} & \textbf{Full} & \textbf{No CLS} & \textbf{No hop embedding} \\
\midrule
Amazon & $0.9046\pm0.0163$ & $0.9030\pm0.0129$ & $0.9047\pm0.0163$ \\
Photo & $0.9492\pm0.0117$ & $0.9506\pm0.0079$ & $0.9491\pm0.0117$ \\
Elliptic & $0.9068\pm0.0254$ & $0.9089\pm0.0224$ & $0.9095\pm0.0194$ \\
T-Finance & $0.8901\pm0.0115$ & $0.8878\pm0.0166$ & $0.8898\pm0.0112$ \\
Tolokers & $0.7345\pm0.0179$ & $0.7349\pm0.0194$ & $0.7346\pm0.0181$ \\
Questions & $0.5843\pm0.0580$ & $0.5837\pm0.0582$ & $0.5843\pm0.0578$ \\
\bottomrule
\end{tabular}

\par\vspace{5pt}
\textbf{AUPRC (trapezoidal)}\\[2pt]
\begin{tabular}{lccc}
\toprule
\textbf{Dataset} & \textbf{Full} & \textbf{No CLS} & \textbf{No hop embedding} \\
\midrule
Amazon & $0.7393\pm0.0258$ & $0.7221\pm0.0070$ & $0.7405\pm0.0261$ \\
Photo & $0.8059\pm0.0289$ & $0.8349\pm0.0225$ & $0.8061\pm0.0289$ \\
Elliptic & $0.7691\pm0.0967$ & $0.7812\pm0.0832$ & $0.7628\pm0.0854$ \\
T-Finance & $0.7100\pm0.0131$ & $0.7075\pm0.0207$ & $0.7098\pm0.0126$ \\
Tolokers & $0.4354\pm0.0212$ & $0.4452\pm0.0219$ & $0.4355\pm0.0213$ \\
Questions & $0.0545\pm0.0080$ & $0.0553\pm0.0097$ & $0.0545\pm0.0080$ \\
\bottomrule
\end{tabular}
\caption{Reader implementation analysis. Entries are five-seed means $\pm$
sample standard deviations.}
\label{tab:reader-ablation}
\end{table}

Table~\ref{tab:reader-ablation} shows that both reader variants remain close
to the full model. Hop embeddings have negligible effect, while mean pooling
yields small mixed changes, indicating that KU-GAD is robust to these reader
choices.

\subsection{Reference-Bias Analysis}
\label{app:reference-bias}

Table~\ref{tab:reference-bias-full} reports the complete five-seed results for
the intervention in Section~\ref{sec:reference-bias}. Bias levels share the
same split seeds, enabling paired comparison; all metrics are computed after
the model and configuration are frozen.

\begin{table}[t]
\centering
\scriptsize
\setlength{\tabcolsep}{3.2pt}
\renewcommand{\arraystretch}{1.02}
\textbf{AUROC}\\[2pt]
\begin{tabular}{lccccc}
\toprule
\textbf{Dataset} & $\boldsymbol{\beta=0}$ & $\boldsymbol{0.5}$ &
$\boldsymbol{1}$ & $\boldsymbol{2}$ & $\boldsymbol{4}$ \\
\midrule
Amazon    & $0.917\pm0.021$ & $0.862\pm0.025$ & $0.844\pm0.044$ & $0.738\pm0.151$ & $0.533\pm0.152$ \\
Photo     & $0.933\pm0.014$ & $0.903\pm0.023$ & $0.823\pm0.013$ & $0.669\pm0.059$ & $0.544\pm0.026$ \\
Elliptic  & $0.897\pm0.032$ & $0.923\pm0.006$ & $0.919\pm0.013$ & $0.913\pm0.007$ & $0.849\pm0.060$ \\
T-Finance & $0.870\pm0.032$ & $0.882\pm0.009$ & $0.890\pm0.006$ & $0.881\pm0.012$ & $0.817\pm0.056$ \\
Tolokers  & $0.729\pm0.016$ & $0.715\pm0.012$ & $0.698\pm0.011$ & $0.669\pm0.016$ & $0.650\pm0.012$ \\
Questions & $0.597\pm0.034$ & $0.475\pm0.018$ & $0.451\pm0.015$ & $0.436\pm0.006$ & $0.428\pm0.006$ \\
\bottomrule
\end{tabular}

\par\vspace{6pt}
\textbf{AUPRC (trapezoidal)}\\[2pt]
\begin{tabular}{lccccc}
\toprule
\textbf{Dataset} & $\boldsymbol{\beta=0}$ & $\boldsymbol{0.5}$ &
$\boldsymbol{1}$ & $\boldsymbol{2}$ & $\boldsymbol{4}$ \\
\midrule
Amazon    & $0.874\pm0.026$ & $0.810\pm0.079$ & $0.766\pm0.108$ & $0.558\pm0.192$ & $0.337\pm0.199$ \\
Photo     & $0.910\pm0.019$ & $0.878\pm0.024$ & $0.772\pm0.030$ & $0.492\pm0.115$ & $0.337\pm0.015$ \\
Elliptic  & $0.886\pm0.033$ & $0.904\pm0.005$ & $0.899\pm0.017$ & $0.884\pm0.010$ & $0.742\pm0.155$ \\
T-Finance & $0.802\pm0.037$ & $0.820\pm0.011$ & $0.822\pm0.006$ & $0.778\pm0.045$ & $0.507\pm0.181$ \\
Tolokers  & $0.755\pm0.019$ & $0.752\pm0.015$ & $0.729\pm0.016$ & $0.691\pm0.022$ & $0.668\pm0.017$ \\
Questions & $0.200\pm0.045$ & $0.117\pm0.005$ & $0.111\pm0.003$ & $0.108\pm0.001$ & $0.107\pm0.002$ \\
\bottomrule
\end{tabular}
\caption{Controlled reference-bias results. Larger $\beta$ increasingly
concentrates the known-normal reference. Severe bias ($\beta=4$) reduces both
AUROC and AUPRC relative to unbiased sampling on all six datasets, while
intermediate responses vary across datasets.}
\label{tab:reference-bias-full}
\end{table}

Because the bias levels use matched split seeds, we also examine paired changes
relative to $\beta=0$. At $\beta=4$, the paired mean AUROC change is negative
on all six datasets, with the largest declines on Amazon and Photo. These
results are consistent with the sensitivity trends shown in
Figure~\ref{fig:reference-bias}.

\subsection{Reference-Budget Sensitivity}
\label{app:reference-budget}

To examine sensitivity to the amount of verified normal supervision, we vary the
nominal candidate-prefix budget over $\{1\%,5\%,10\%,15\%\}$ while keeping
the shared fixed optimization profile and the label-free-selected
propagation-depth/checkpoint profiles
fixed. The four reference sets are nested within each split, and all budget
levels are evaluated on the same
$U_{\mathrm{eval}}=V\setminus K_{15\%}$ population after score freezing. The
matrix covers six datasets, four budget levels, and five seeds, for a total of
120 formal trials. DGraph is omitted because its target-node/background
protocol is not population-equivalent to the all-node candidate-prefix
construction used for the other six datasets.

\begin{figure*}[t]
\centering
\includegraphics[width=0.95\linewidth]{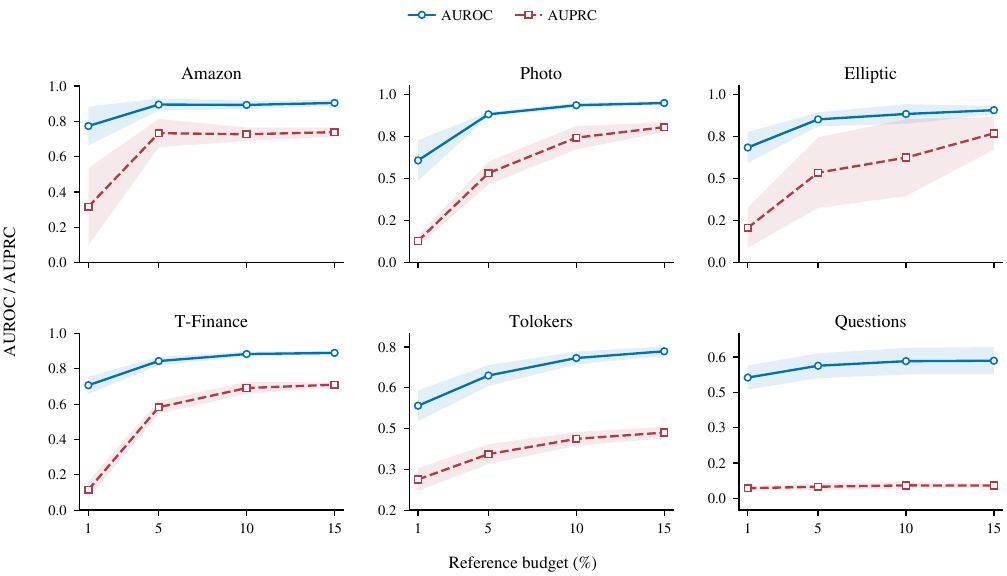}
\caption{Reference-budget sensitivity across six shared-protocol datasets.
Curves show five-seed mean AUROC and AUPRC as the verified-normal
candidate-prefix budget increases from 1\% to 15\%; shaded regions indicate
sample standard deviation. Y-axis ranges are dataset-specific for readability.}
\label{fig:reference-budget}
\end{figure*}

Figure~\ref{fig:reference-budget} summarizes the reference-budget sensitivity. Overall, increasing the reference budget substantially improves performance:
the 15\% arm improves both metrics over the 1\% arm in every paired seed
comparison across all six datasets. Intermediate gains vary across datasets,
with 15\% giving the highest mean AUPRC on five of the six datasets.

Because each candidate prefix is filtered to retain only benchmark-label-$0$
nodes, the actual reference fraction is slightly below the nominal budget. At
the 15\% setting, the mean $|K|/N$ ranges from 11.7\% to 14.6\% across the six
datasets.

\subsection{Oracle Mixture-Strength Analysis}
\label{app:mixture-strength}

The Population Ranking Equivalence proposition shows that the anomaly mixture preserves
the ideal likelihood-ratio ordering under its population assumptions, whereas a
small anomaly contribution compresses the score differences available to a finite
learner. We examine this finite-model effect with an oracle intervention over
$\widetilde{\pi}\in\{0.15,0.25,0.40,0.60,0.80,1.00\}$ and compare it with the
natural-mixture anchor $\pi_{\mathrm{train}}$. The intervention keeps $U$
membership, $K$, initialization, optimization profile, and training budget fixed;
ground-truth anomaly identities are used to construct the oracle weights and for
post-hoc analysis only.

\begin{table*}[t]
\centering
\scriptsize
\setlength{\tabcolsep}{4.0pt}
\renewcommand{\arraystretch}{1.0}
\begin{tabular}{lcccc}
\toprule
\textbf{$\widetilde{\pi}$} & \textbf{Amazon} & \textbf{Photo} &
\textbf{Elliptic} & \textbf{T-Finance} \\
\midrule
\multicolumn{5}{l}{\textit{Fixed reader on strict $U_{\mathrm{cross}}$}} \\
$\pi_{\mathrm{train}}$ & 0.9313/0.8610 & 0.8439/0.6017 & 0.5407/0.1905 & 0.8862/0.6922 \\
0.15 & 0.9419/0.8697 & 0.8639/0.6460 & 0.5581/0.1967 & 0.8918/0.7148 \\
0.25 & 0.9508/0.8778 & 0.8920/0.7124 & 0.5988/0.2130 & 0.8948/0.7215 \\
0.40 & 0.9580/0.8858 & 0.9167/0.7736 & 0.6463/0.2361 & 0.8978/0.7283 \\
0.60 & 0.9642/0.8945 & 0.9396/0.8328 & 0.6818/0.2555 & 0.9007/0.7349 \\
0.80 & 0.9690/0.9029 & 0.9614/0.8876 & 0.7025/0.2689 & 0.9032/0.7407 \\
1.00 & 0.9736/0.9152 & 0.9894/0.9537 & 0.7150/0.2786 & 0.9058/0.7442 \\
\midrule
\multicolumn{5}{l}{\textit{End-to-end on strict $U_{\mathrm{cross}}$}} \\
$\pi_{\mathrm{train}}$ & 0.9276/0.8662 & 0.9049/0.7628 & 0.8983/0.8216 & 0.8516/0.6486 \\
0.15 & 0.9483/0.8847 & 0.9363/0.8255 & 0.9155/0.8621 & 0.9037/0.7896 \\
0.25 & 0.9590/0.8986 & 0.9600/0.8881 & 0.9375/0.8967 & 0.9181/0.8144 \\
0.40 & 0.9673/0.9104 & 0.9704/0.9136 & 0.9533/0.9158 & 0.9273/0.8232 \\
0.60 & 0.9720/0.9172 & 0.9765/0.9241 & 0.9640/0.9263 & 0.9314/0.8293 \\
0.80 & 0.9748/0.9189 & 0.9803/0.9304 & 0.9681/0.9302 & 0.9351/0.8324 \\
1.00 & 0.9765/0.9253 & 0.9820/0.9321 & 0.9717/0.9346 & 0.9361/0.8328 \\
\midrule
\multicolumn{5}{l}{\textit{Full-U}} \\
$\pi_{\mathrm{train}}$ & 0.9478/0.8452 & 0.9032/0.6733 & 0.9060/0.8011 & 0.8499/0.5817 \\
0.15 & 0.9605/0.8603 & 0.9362/0.7525 & 0.9195/0.8278 & 0.9100/0.7541 \\
0.25 & 0.9685/0.8752 & 0.9621/0.8362 & 0.9416/0.8610 & 0.9250/0.7799 \\
0.40 & 0.9730/0.8867 & 0.9725/0.8720 & 0.9564/0.8896 & 0.9298/0.7917 \\
0.60 & 0.9755/0.8929 & 0.9804/0.8923 & 0.9681/0.9073 & 0.9362/0.7908 \\
0.80 & 0.9781/0.8947 & 0.9854/0.9001 & 0.9725/0.8967 & 0.9417/0.8022 \\
1.00 & 0.9797/0.9029 & 0.9877/0.9038 & 0.9753/0.9097 & 0.9453/0.8043 \\
\bottomrule
\end{tabular}
\caption{Label-controlled oracle target-mixture-strength diagnostic. Entries are
five-seed mean AUROC/step-wise AP. Fixed-reader and end-to-end results use strict
$U_{\mathrm{cross}}$; Full-U uses its complete scored $U$. All aligned oracle
doses use ground-truth anomaly identities and are excluded from the label-free
detection protocol.}
\label{tab:mixture-strength}
\end{table*}

Table~\ref{tab:mixture-strength} reports the oracle mixture-strength results. The fixed-reader and end-to-end trajectories increase throughout the oracle
sweep, and every Full-U dose improves over the natural-mixture anchor in all
four datasets. Full-U shows two small local AP reversals at intermediate doses,
but the overall trajectory is strongly positive. The diagnostic therefore
supports the finite-model mixture-dilution interpretation.

\FloatBarrier
\section{Label-Free Configuration Protocol}
\label{app:selector-protocol}

The label-free configuration procedure is applied in two stages. It first
chooses $H$ by maximizing mean held-out $K/U$ membership AUC over
$H\in\{0,\ldots,20\}$, then fixes that depth and selects the optimizer
checkpoint by the same criterion. Neither stage uses anomaly outcomes. The
selected configurations and proxy AUCs are summarized below.

\begin{center}
\scriptsize
\setlength{\tabcolsep}{2.2pt}
\renewcommand{\arraystretch}{0.96}
\begin{tabular}{lrrrrrrr}
\toprule
& \textbf{Amazon} & \textbf{Photo} & \textbf{Elliptic} &
\textbf{T-Finance} & \textbf{Tolokers} & \textbf{Questions} & \textbf{DGraph} \\
\midrule
$H$ & 9 & 7 & 0 & 15 & 11 & 20 & 5 \\
Step & 32 & 32 & 1024 & 256 & 64 & 64 & 4096 \\
AUC$_H$/AUC$_{\mathrm{step}}$
& .532/.532 & .550/.554 & .541/.543 & .521/.524
& .557/.557 & .507/.505 & .694/.707 \\
\bottomrule
\end{tabular}
\end{center}

Values aggregate five development seeds and five deterministic membership
folds; checkpoint margins range from $0.00025$ to $0.00815$. Questions is the
weakest proxy case and selects the search-boundary value $H=20$. On Amazon, a
finer post-freeze diagnostic still selects step 32 by membership AUC, while a
later checkpoint yields better anomaly metrics despite lower membership AUC,
indicating proxy--outcome misalignment.

\end{document}